\documentclass{article}

\usepackage{microtype}
\usepackage{graphicx}
\usepackage{subcaption}
\usepackage{booktabs}
\usepackage{hyperref}

\usepackage[preprint]{icml2027}

\usepackage{amsmath}
\usepackage{amssymb}
\usepackage{mathtools}
\usepackage{amsthm}

\usepackage[capitalize,noabbrev]{cleveref}

\theoremstyle{plain}

\theoremstyle{definition}

\theoremstyle{remark}

\icmltitlerunning{Code-as-VAE: Executable Program Latents for Video Reconstruction}

\begin{document}

\twocolumn[
  \icmltitle{Code-as-VAE: Executable Program Latents for \\
    Video Reconstruction}

  \icmlsetsymbol{equal}{*}

  \begin{icmlauthorlist}
    \icmlauthor{Hongzhu Yi}{ucas}
    \icmlauthor{Yujia Yang}{ucas}
    \icmlauthor{Yuanxiang Wang}{ucas}
    \icmlauthor{Tong Li}{washu}
    \icmlauthor{Zhenyu Guan}{ucas}
    \icmlauthor{Tianyu Zong}{ucas}
    \icmlauthor{Jiahuan Chen}{sjtu}
    \icmlauthor{Chenxi Bao}{ucas}
    \icmlauthor{Tiankun Yang}{ucas}
    \icmlauthor{Xinming Wang}{casia}
    \icmlauthor{Ruilin Gao}{cmu}
    \icmlauthor{BingKang Shi}{ucas}
    \icmlauthor{Zining Wang}{ucas}
    \icmlauthor{Yibo Wang}{nku}
    \icmlauthor{Hao Liu}{ucas}
    \icmlauthor{Jungang Xu}{ucas}
  \end{icmlauthorlist}

  \icmlaffiliation{ucas}{UCAS}
  \icmlaffiliation{washu}{WashU}
  \icmlaffiliation{sjtu}{SJTU}
  \icmlaffiliation{casia}{CASIA}
  \icmlaffiliation{cmu}{CMU}
  \icmlaffiliation{nku}{NKU}

  \icmlcorrespondingauthor{Jungang Xu}{xujg@ucas.ac.cn}

  \icmlkeywords{Video Representation, Executable Latent, Video Reconstruction, Vision-Language Agents, ICML}

  \vskip 0.3in
]

\printAffiliationsAndNotice{}

\begin{abstract}
  Recent code-as-video approaches leverage agents to author scripts for generating 3D scenes, yet still exhibit a pronounced realism gap relative to natural videos; meanwhile, classical video codecs and neural video autoencoders achieve high-fidelity real-video reconstruction at the cost of opaque bitstreams or black-box latent tensors that lack human readability and strictly localized editability. Inspired by latent video diffusion models that first train an encoding-and-reconstruction model, we introduce \textbf{Code-as-VAE}, which for the first time adopts executable visual programs executed by a fixed deterministic YUV interpreter as the latent representation for real videos. By decoupling compact symbolic planning from low-level block search and training an open-source vision-language agent with supervised fine-tuning and GRPO reinforcement learning using verifiable execution rewards, our approach achieves high-fidelity, rate-controllable, and spillover-free code-based reconstruction of real videos.

  \smallskip\noindent
  \textbf{GitHub:} \url{https://github.com/yhz5613813/Code-as-VAE} \\
  \textbf{Hugging Face:} \url{https://huggingface.co/hongzhuyi/CodeAsVAE-Qwen3.5-9B-GRPO}
\end{abstract}

\begin{figure*}[t]
  \centering
  \includegraphics[width=\textwidth]{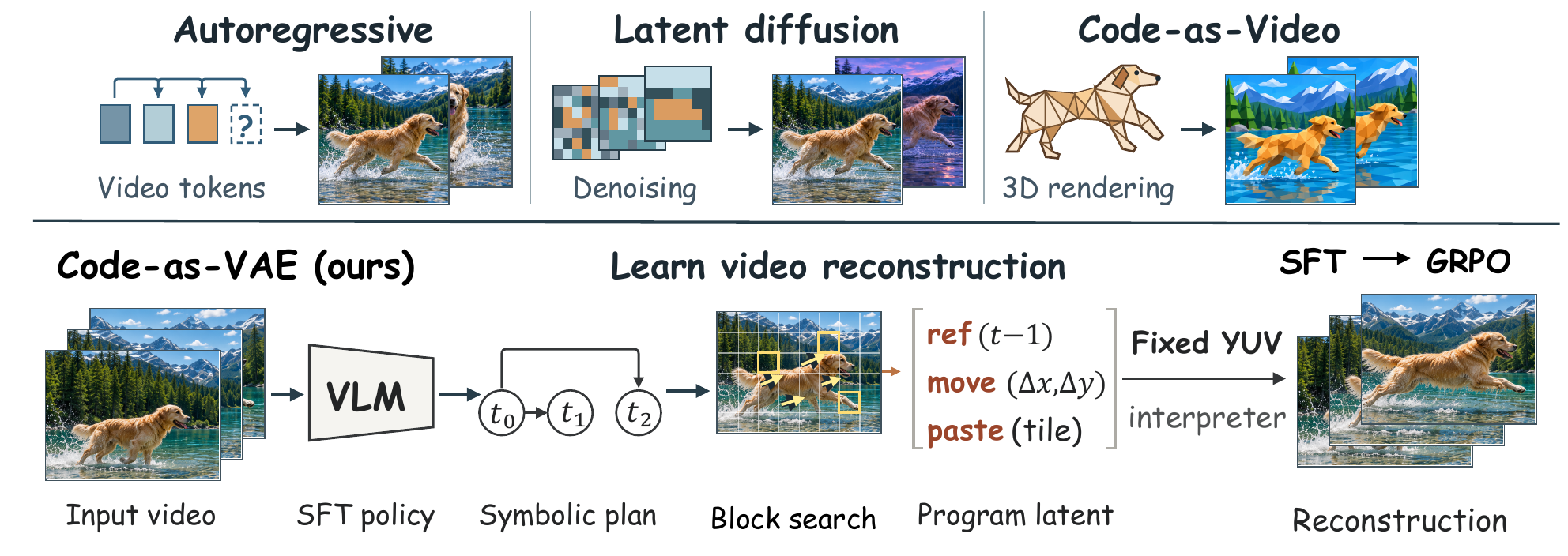}
  \caption{\textbf{Overview of Code-as-VAE.} Top: autoregressive video tokens, latent diffusion, and code-driven 3D rendering. Bottom: a vision-language model maps an input video to a compact symbolic plan specifying causal frame references and operator settings. A deterministic realizer performs block motion search and texture-tile extraction to construct an executable program latent, illustrated by reference, motion, and tile-pasting operations. A fixed YUV interpreter executes this program to reconstruct the video. The policy is trained with supervised fine-tuning (SFT), followed by GRPO with verifiable execution rewards for reconstruction quality, serialized byte size, and program validity. }
  \label{fig:overview}
\end{figure*}

\section{Introduction}

Programmatic visual synthesis has recently sparked growing research interest under the code-as-video paradigm, where multimodal agents author executable scripts for rendering engines such as Blender~\citep{hu2024scenecraft,sun20253dgpt,huang2024blenderalchemy} as well as vector and CAD tools~\citep{rodriguez2025starvector,doris2025cadcoder,yi2026brep}. By expressing visual content as explicit code, these methods offer transparent structural interpretability and fine-grained spatiotemporal control over objects, cameras, and scene layouts. Nevertheless, because such scripts rely on simplified geometry and procedural shaders, the resulting synthetic renders exhibit a noticeable gap relative to natural videos and lag substantially behind modern video diffusion models~\citep{blattmann2023stable,yang2025cogvideox,hunyuanimage3,wang2026opis} in visual realism and photometric richness.

Conversely, existing representations that faithfully reconstruct natural videos---ranging from classical hybrid codecs such as H.264, HEVC, and AV1~\citep{wiegand2003overview,sullivan2012overview,han2021technical} to neural video compression and latent video autoencoders~\citep{lu2019dvc,li2021deep,yu2024language,himmel2026,deltajepa2026,zeng2026omnisid}---encode pixel streams into opaque bitstreams or continuous neural tensors. While effective in rate-distortion or perceptual quality, these representations resist human inspection and surgical editing~\citep{yi2026omniiie,yi2026vdebench,yi2026manifold}, as altering even a short temporal segment typically necessitates full re-encoding or introduces unintended artifacts across neighboring frames. Taking inspiration from the evolution of latent video diffusion models, which first train a compact video autoencoder to establish a reliable latent representation before building downstream capabilities upon it~\citep{yu2024language,yang2025cogvideox}, we investigate whether an open-source agentic model~\citep{wang2026hitchhiker,yu2026beyond_allinone} can follow the same foundational principle by first learning to encode and reconstruct real videos directly in code space.

Realizing code-based reconstruction on natural videos poses a nontrivial challenge: asking a vision-language model to directly emit dense motion fields or large texture arrays incurs severe token overhead and frequent syntax failures. To overcome this bottleneck, we introduce \textbf{Code-as-VAE}, a framework that adopts a human-readable, executable program as the video latent representation (Figure~\ref{fig:overview}). Grounded in a fixed deterministic interpreter operating on planar YUV frames, each program composes lightweight temporal referencing, global camera warps, integer block motion, photometric adjustments, and sparse texture refreshes. Crucially, we decouple high-level structural planning from low-level pixel search via a compact symbolic plan interface (roughly $2\,\text{KB}$ for a 64-frame clip), allowing the agent to reason over frame dependencies and refresh budgets while delegating exact block matching to a deterministic realizer.

Built upon an open-source agent model, we train this reconstruction policy in two stages: supervised fine-tuning (SFT) over single-pass symbolic plans and multi-turn ReAct tool trajectories~\citep{yao2023react,yu2025browseragent,yu2026scoperouter}, followed by reinforcement learning via GRPO~\citep{shao2024deepseekmath,yi2026poer,wang2026mralign} with verifiable execution rewards from the interpreter. Across diverse real-video clips from the UME-R1 and MMEB-V2 benchmarks~\citep{lan2026umer1,meng2026vlm2vecv2,yu2026shotfinder,yu2026misinfo}, our agent achieves 100\% valid execution, improves single-pass reconstruction to 38.38\,dB mean PSNR (39.50\,dB median), and supports strictly localized editing without cross-frame spillover.

Our main contributions are summarized as follows:
\begin{itemize}
  \item \textbf{Executable Code Latents for Real Videos.} We formulate real videos as deterministic YUV programs, aligning bitrate with serialized size and enabling bit-exact localized editing.
  \item \textbf{SFT and Execution-Rewarded RL for Reconstruction.} Decoupling symbolic planning from block search, we train an open-source agent with SFT and GRPO execution rewards for 100\% valid, high-PSNR video reconstruction.
\end{itemize}

\section{Related Work}

\paragraph{Video Representations and Codecs.}
Classical hybrid video codecs such as H.264~\citep{wiegand2003overview}, HEVC~\citep{sullivan2012overview}, and AV1~\citep{han2021technical} achieve strong rate-distortion performance through hand-crafted block prediction and entropy coding, whereas neural video compression~\citep{lu2019dvc,li2021deep} and latent video autoencoders~\citep{blattmann2023stable,yu2024language,yang2025cogvideox,himmel2026,deltajepa2026,jin2026concordrec,zong2026l2dir,zong2026tncme} encode pixel sequences into continuous or quantized neural latents. Despite their success, both compressed bitstreams and neural latent tensors remain opaque to human inspection, and modifying a local temporal segment typically requires full re-encoding or induces unintended artifacts across surrounding frames. In contrast, Code-as-VAE represents videos as structured, human-readable programs executed by a fixed deterministic interpreter, enabling transparent inspection, exact rate accounting, and strictly localized temporal editing~\citep{yi2026omniiie,yi2026vdebench,yu2026shotfinder_arxiv}.

\paragraph{Programmatic Visual Synthesis and VLM Agents.}
A parallel line of work leverages large language and vision-language models~\citep{wang2026hitchhiker,shi2026fairgamer,yu2026paperx} to synthesize executable graphics and 3D scenes through scripts in Blender~\citep{hu2024scenecraft,sun20253dgpt,huang2024blenderalchemy,gu2025blendergym}, SVG~\citep{rodriguez2025starvector}, or CAD~\citep{doris2025cadcoder,yi2026brep}, often enhanced by multi-turn reasoning and execution-feedback optimization~\citep{yao2023react,wu2024vdebugger,shao2024deepseekmath,yu2025browseragent,yu2026nonadversarial,yi2026poer,wang2026mralign,yu2026scoperouter} for reliable tool use. While these approaches excel at compositional geometry and explicit structural control, they remain largely confined to synthetic rendering domains and fall short of capturing the rich textures and photometric complexity of natural videos. Inspired by latent video autoencoders, Code-as-VAE bridges this gap by grounding executable visual programs directly in real-video reconstruction via verifiable execution rewards, extending programmatic representations to photorealistic natural video fidelity~\citep{hunyuanimage3,yi2026manifold,wang2026opis}.

\section{Method}

Figure~\ref{fig:overview} summarizes \textbf{Code-as-VAE}, a framework that replaces black-box neural latent tensors with human-readable, executable video programs. Specifically, we first express a video as compact code via lightweight per-frame operations on planar YUV 4:2:0 frames, measuring bitrate and distortion directly from serialized program size and reconstruction error. We then decouple high-level structural planning from low-level pixel search and train an open-source vision-language agent in two stages---supervised fine-tuning (SFT) followed by GRPO reinforcement learning with execution rewards---to reconstruct natural videos in code space with high fidelity.

\subsection{Executable Program Representation}

Before encoding a video, we organize each frame $X_t = (Y_t, U_t, V_t)$ in planar YUV 4:2:0 format, a standard representation in video coding that separates a full-resolution luma plane $Y_t \in \{0,\dots,255\}^{H\times W}$ from two $2\times$-subsampled chroma planes $U_t, V_t \in \{0,\dots,255\}^{(H/2)\times(W/2)}$. Building on this format, any $T$-frame clip $X = \{X_t\}_{t=0}^{T-1}$ is modeled as a deterministic sequence of per-frame operations $\mathcal{P} = \{o_t\}_{t=0}^{T-1}$ executed sequentially by a fixed interpreter (\texttt{proglat}). Each frame $t$ initializes its base canvas $B_t$ from either an independently JPEG-encoded keyframe texture ($k_t$) or a previously reconstructed reference frame ($\hat{X}_{r_t}$ with $r_t < t$) in a causal directed acyclic graph~\citep{yu2026paperx,zhang2026ddgl}, and then applies a chain of texture and motion operators---global affine camera warping ($\mathcal{O}_a$), $16\times 16$ integer block motion compensation ($\mathcal{O}_m$), separable Gaussian blur ($\mathcal{O}_s$), global luma gain and bias ($\mathcal{O}_g$), and per-macroblock luma offsets ($\mathcal{O}_d$)---followed by sparse $16\times 16$ texture-tile pasting from a shared JPEG atlas $A$ via a macroblock refresh mask $M_t \in \{0,1\}^{(H/16)\times(W/16)}$ (broadcast across YUV planes) and decoded atlas tiles $A_t$ to bridge inter-keyframe motion and reconstruct the frame:
\begin{equation}
\begin{aligned}
  \tilde{X}_t &= \big(\mathcal{O}_d \circ \mathcal{O}_g \circ \mathcal{O}_s \circ \mathcal{O}_m \circ \mathcal{O}_a\big)(B_t), \\
  \hat{X}_t &= (1 - M_t) \odot \tilde{X}_t + M_t \odot A_t.
\end{aligned}
\end{equation}

To assess reconstruction quality and the rate-distortion trade-off, we measure the plane-weighted mean squared error $\mathrm{MSE}(\hat{X}, X)$ across all Y, U, and V samples (yielding $\mathrm{PSNR} = 10\log_{10}(255^2 / \mathrm{MSE})$) together with the rate-distortion score:
\begin{equation}
\begin{aligned}
  &S_{\mathrm{RD}}(\mathcal{P}, X) = -\log_2 |\mathrm{Bytes}(\mathcal{P})| \\
  &\quad - \lambda \log_{10}\!\big(1 + \mathrm{MSE}(\hat{X}, X)\big),
\end{aligned}
\end{equation}
where $|\mathrm{Bytes}(\mathcal{P})|$ equals the exact serialized byte length of the program container and $\lambda = 2.0$.

\subsection{Agentic Video Reconstruction via SFT and GRPO}

Forcing a vision-language model to directly emit dense motion vectors or large texture arrays is token-inefficient and prone to syntax errors. Therefore, we decouple high-level structural planning from low-level pixel search~\citep{yu2026beyond_allinone}: the model outputs only a lightweight symbolic \texttt{plan} $\pi_{\mathrm{sym}} = \{p_t\}_{t=0}^{T-1}$ (roughly $2\,\text{KB}$ for a 64-frame clip), where given frames $X$ and an optional byte budget $B$, each frame entry $p_t = (s_t, \theta_t^{\mathrm{glob}}, \omega_t, c_t)$ specifies only the reference source $s_t$, optional global affine/blur/gain parameters $\theta_t^{\mathrm{glob}}$, binary flags $\omega_t$ enabling block motion and luma offsets, and a refresh block count $c_t$. A deterministic realizer $\mathcal{R}(\pi_{\mathrm{sym}}, X)$ then solves the low-level parameters per macroblock $b$: within local search radius $r = 20$, it finds the integer displacement $\mathbf{v}_b^*$ minimizing the $16\times 16$ luma sum of absolute differences ($\mathrm{SAD}_b$) with displacement penalty $\lambda_{\mathrm{mv}} = 4$, fits residual luma means above a dead-zone threshold as luma offsets, and uses $\mathrm{TopK}_{c_t}$ to select the $c_t$ macroblocks with highest intermediate prediction error $e_b$ as the refresh mask $M_t$ (zeroing motion and offsets on refreshed blocks before packing the tile atlas into $\mathcal{P} = \mathcal{R}(\pi_{\mathrm{sym}}, X)$):
\begin{equation}
\begin{gathered}
  \mathbf{v}_b^* = \arg\min_{\|(\delta_x,\delta_y)\|_\infty \le r} \big[\mathrm{SAD}_b(\delta_x,\delta_y) + \lambda_{\mathrm{mv}}(|\delta_x|{+}|\delta_y|)\big], \\
  M_t = \mathrm{TopK}_{c_t}\big(\{e_b\}_b\big).
\end{gathered}
\end{equation}

We train the open-source model (\texttt{Qwen3.5-9B}) in two stages. First, supervised fine-tuning (SFT) learns from solutions generated by the deterministic search teacher~\citep{wu2026spectral_distill}, covering both single-pass full-plan synthesis and multi-turn interactive ReAct tool trajectories~\citep{yao2023react,yu2025browseragent} that iteratively refine residuals (\texttt{motion}, \texttt{offsets}, \texttt{blur}, \texttt{gain}, \texttt{affine}, \texttt{refresh}, and \texttt{commit}). Second, we refine the policy with GRPO reinforcement learning~\citep{shao2024deepseekmath,yi2026poer}: candidate programs are executed directly through the interpreter to compute a total reward $r_i = w_{\mathrm{rd}}\, r_{\mathrm{exec}}(y_i) + w_{\mathrm{int}}\, r_{\mathrm{int}}(y_i)$ ($w_{\mathrm{rd}} = 1.0$, $w_{\mathrm{int}} = 0.5$) combining the execution score $r_{\mathrm{exec}}$ with formatting and anti-leakage checks $r_{\mathrm{int}}$~\citep{wang2026mralign}. For valid single-pass plans, $r_{\mathrm{exec}}(y_i)$ jointly scores relative rate-distortion gain $\Delta S_{\mathrm{RD}}$, quality gain $\Delta \mathrm{PSNR}$, and byte-budget compliance $r_{\mathrm{bud}}(y_i, B)$ against the teacher reference:
\begin{equation}
\begin{aligned}
  &r_{\mathrm{exec}}(y_i) = 1 + 1.5\,\mathrm{clip}(\Delta S_{\mathrm{RD}}, -3, 3) \\
  &\quad + \mathrm{clip}(\Delta \mathrm{PSNR}/2, -2, 2) + r_{\mathrm{bud}}(y_i, B).
\end{aligned}
\end{equation}

For each prompt $q$, we sample a group $\{y_i\}_{i=1}^G$ from $\pi_{\theta_{\mathrm{old}}}$, normalize rewards into group advantages $\hat{A}_i = (r_i - \bar{r}) / \sigma_r$, and optimize the clipped policy objective with KL regularization ($\beta = 0.02$) and importance sampling ratio $\rho_i = \pi_\theta(y_i \mid q) / \pi_{\theta_{\mathrm{old}}}(y_i \mid q)$, encouraging valid program synthesis with an improved quality-compression balance:
\begin{equation}
\begin{aligned}
  &\mathcal{J}_{\mathrm{GRPO}}(\theta) = \mathbb{E}_{q,\{y_i\}}\!\Bigg[\frac{1}{G}\sum_{i=1}^{G} \min\!\Big(\rho_i \hat{A}_i, \\
  &\quad \mathrm{clip}(\rho_i, 1{-}\epsilon, 1{+}\epsilon)\hat{A}_i\Big) - \beta\, D_{\mathrm{KL}}\!\big(\pi_\theta \,\|\, \pi_{\mathrm{ref}}\big)\Bigg].
\end{aligned}
\end{equation}

\section{Experiments}

\subsection{Dataset and Training Setup}

Our training corpus is drawn from eight diverse video datasets~\citep{lan2026umer1,yu2026omnideepsearch,meng2026vlm2vecv2,zong2026l2dir,zong2026tncme,zong2025tncse,zong2026jtcse}: ActivityNetQA, Breakfast, Charades-STA, HMDB51, Kinetics-700, QVHighlight, Something-Something v2, and UCF101~\citep{yi2025lcgc,yi2025abm,yu2026misinfo,yu2026shotfinder,yu2026shotfinder_arxiv,xie2025moreisbetter,xie2025zeroes,wang2025emotion}. After generating 81,972 ground-truth real-clip programs with our deterministic search encoder across multiple rate-distortion configurations, we partition the corpus strictly at the video level into 6,200 training clips, 346 validation clips, and 285 out-of-distribution validation clips (holding out 15\% of short 8-frame clips from Charades-STA and QVHighlight) for our experiments.

\begin{figure*}[t]
\begin{center}
\includegraphics[width=0.98\textwidth]{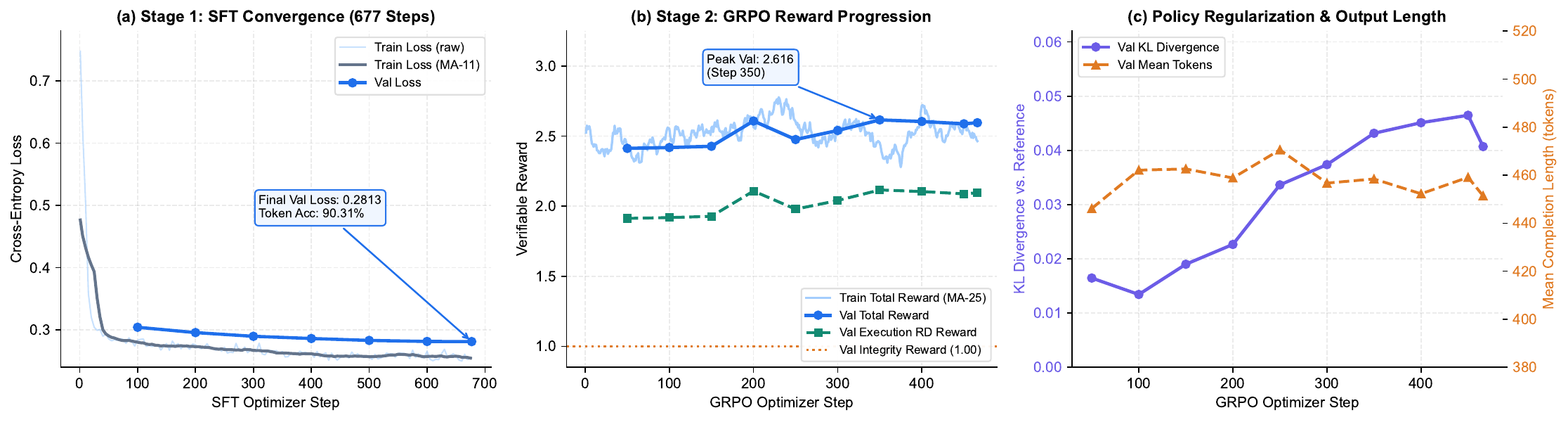}
\end{center}
\caption{Two-stage optimization dynamics of \texttt{Qwen3.5-9B}. (a) Stage 1 SFT reduces validation cross-entropy loss from $0.3043$ to $0.2813$ ($90.31\%$ token accuracy). (b) Stage 2 GRPO improves validation total reward from $2.413$ to a peak of $2.616$ at step 350 ($2.596$ final) while keeping structural integrity at $1.00$. (c) Policy KL divergence remains bounded ($0.0165$--$0.0465$) with stable completion lengths around $450$--$470$ tokens.}
\label{fig:training_dynamics}
\end{figure*}

We use \texttt{Qwen3.5-9B} as the base model and train with LoRA for one epoch per stage. During SFT, the model is jointly trained on 64,979 samples, comprising 31,563 real-clip symbolic plans, 2,888 rendered synthetic plans, and 30,528 replayed multi-turn ReAct tool trajectories. During RL, we continue training the SFT checkpoint via GRPO on 3,000 filtered prompts, sampling 6 rollouts per prompt with a KL penalty of $\beta = 0.02$ and a learning rate of $10^{-5}$, directly using the verifiable execution rewards introduced earlier. Figure~\ref{fig:training_dynamics} plots the optimization dynamics across both stages: SFT steadily reduces validation loss to $0.2813$ ($90.31\%$ token accuracy) over 677 steps, and GRPO lifts mean validation reward from $2.413$ to a peak of $2.616$ over 466 steps while maintaining $1.00$ structural integrity and bounded KL divergence ($0.0165$--$0.0465$).

\subsection{Video Reconstruction Results}

\begin{figure*}[t]
\begin{center}
\includegraphics[width=0.98\textwidth]{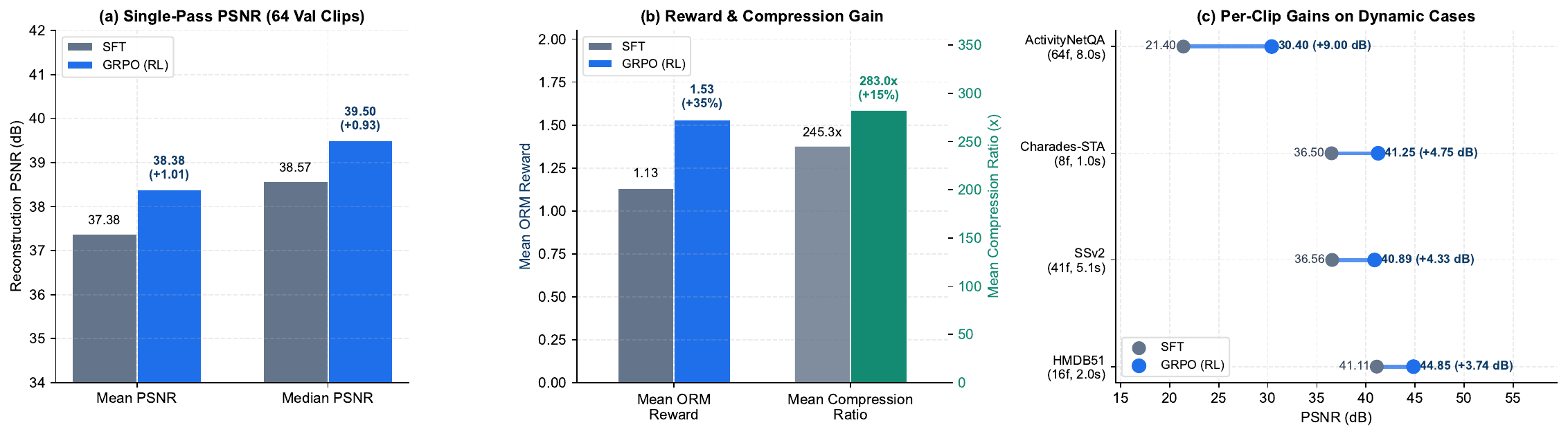}
\end{center}
\caption{Quantitative comparison between SFT and GRPO on held-out validation clips. (a) Mean and median single-pass PSNR across 64 validation clips ($+1.01\,\text{dB}$ and $+0.93\,\text{dB}$ gains). (b) Mean ORM reward ($+35\%$) and compression ratio ($+15\%$) improvements. (c) Per-clip PSNR gains on dynamic validation cases across four datasets ($+3.74\,\text{dB}$ to $+9.00\,\text{dB}$).}
\label{fig:sft_vs_grpo_eval}
\end{figure*}

We evaluate both the SFT model (\texttt{Qwen3.5-9B-agent-sft}) and the RL-refined model (\texttt{Qwen3.5-9B-agent-grpo}) on validation clips for single-pass symbolic plan synthesis (64 clips). As summarized in Table~\ref{tab:plan_eval} and Figure~\ref{fig:sft_vs_grpo_eval}, both models achieve a 100.0\% valid executable rate, confirming that symbolic planning eliminates syntax failures. Crucially, optimizing with verifiable execution rewards via GRPO improves single-pass reconstruction quality by \textbf{+1.01\,dB} in mean PSNR (from 37.38\,dB to 38.38\,dB) and \textbf{+0.93\,dB} in median PSNR (from 38.57\,dB to 39.50\,dB), while raising the mean ORM reward from 1.13 to 1.53 and improving the mean rate-distortion score from $-18.45$ to $-18.39$ at a mean compression ratio of $283.0\times$ (with mean program size shifting from 122.4\,KB to 144.1\,KB). On challenging dynamic clips, GRPO allocates refresh capacity more effectively, yielding per-clip gains such as $+9.00\,\text{dB}$ on ActivityNetQA (21.40 to 30.40\,dB), $+4.33\,\text{dB}$ on Something-Something v2 (36.56 to 40.89\,dB), and $+4.19\,\text{dB}$ on Charades-STA (33.24 to 37.43\,dB).

\begin{table}[t]
\caption{Single-pass symbolic \texttt{plan} reconstruction on 64 unseen validation clips comparing SFT and GRPO policies.}
\label{tab:plan_eval}
\vskip 0.1in
\begin{center}
\begin{small}
\begin{tabular}{lcc}
\toprule
Metric & SFT & GRPO (RL) \\
\midrule
Valid Executable Rate (\%) $\uparrow$ & 100.0 & 100.0 \\
Mean PSNR (dB) $\uparrow$ & 37.38 & \textbf{38.38} \\
Median PSNR (dB) $\uparrow$ & 38.57 & \textbf{39.50} \\
Mean Program Size (KB) & 122.4 & 144.1 \\
Mean Compression Ratio & 245.3$\times$ & 283.0$\times$ \\
Mean RD Score $\uparrow$ & $-18.45$ & \textbf{$-18.39$} \\
Mean ORM Reward $\uparrow$ & 1.13 & \textbf{1.53} \\
Within-Budget Rate (\%) $\uparrow$ & \textbf{93.75} & 81.25 \\
\bottomrule
\end{tabular}
\end{small}
\end{center}
\vskip -0.1in
\end{table}

\begin{figure*}[t]
\begin{center}
\includegraphics[width=0.96\textwidth]{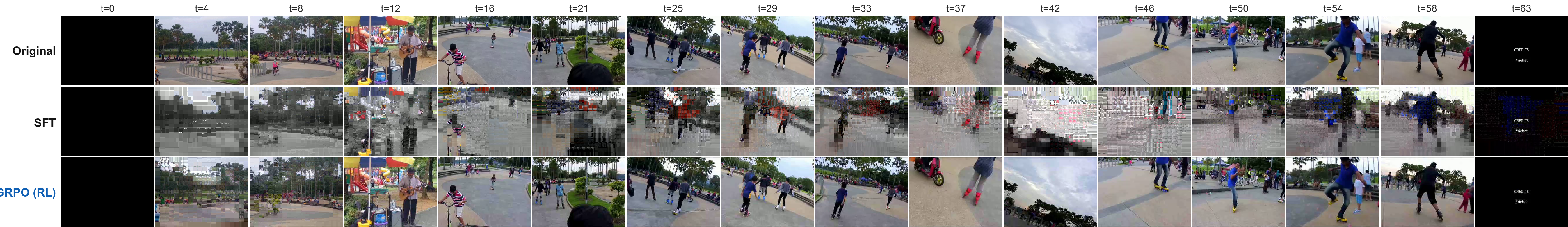}\\[2pt]
{\footnotesize (a) ActivityNetQA (64 frames, 8.0\,s): SFT $21.40\,\text{dB}$ $\rightarrow$ GRPO $30.40\,\text{dB}$ ($+9.00\,\text{dB}$)} \\[6pt]
\includegraphics[width=0.96\textwidth]{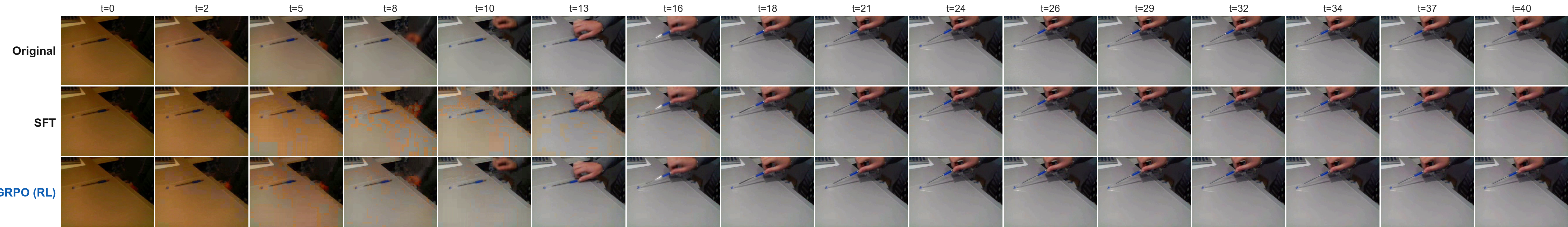}\\[2pt]
{\footnotesize (b) Something-Something v2 (41 frames, 5.1\,s): SFT $36.56\,\text{dB}$ $\rightarrow$ GRPO $40.89\,\text{dB}$ ($+4.33\,\text{dB}$)} \\[6pt]
\includegraphics[width=0.96\textwidth]{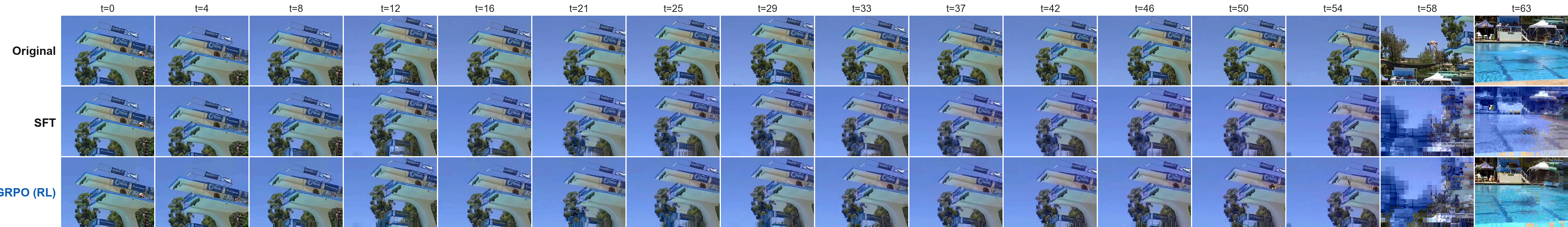}\\[2pt]
{\footnotesize (c) ActivityNetQA (64 frames, 8.0\,s): 16 uniformly sampled frames across $t \in [0, 63]$}
\end{center}
\caption{Qualitative 16-frame filmstrip comparison across three long unseen validation videos ($41$--$64$ frames, $5.1$--$8.0\,\text{s}$). Each panel aligns 16 uniformly sampled frames across time $t$ for Original (top), SFT (middle), and GRPO (bottom). GRPO effectively suppresses temporal ghosting and block artifacts under large motion and scene transitions.}
\label{fig:qualitative_cases}
\end{figure*}

Figure~\ref{fig:qualitative_cases} visually compares 16-frame sequences from the original videos, SFT, and GRPO across three long validation cases. Under rapid motion or scene transitions, SFT frequently under-allocates macroblock refreshes and leaves visible ghosting or blocky smearing around moving subjects and foreground objects. By contrast, GRPO learns to allocate keyframe references and texture-tile refreshes where temporal changes occur, restoring crisp facial details, hand-object boundaries, and background structure consistent with the original video.

\subsection{Rate-Distortion, Operator, and Editing Analysis}

\begin{figure*}[t]
\begin{center}
\includegraphics[width=0.98\textwidth]{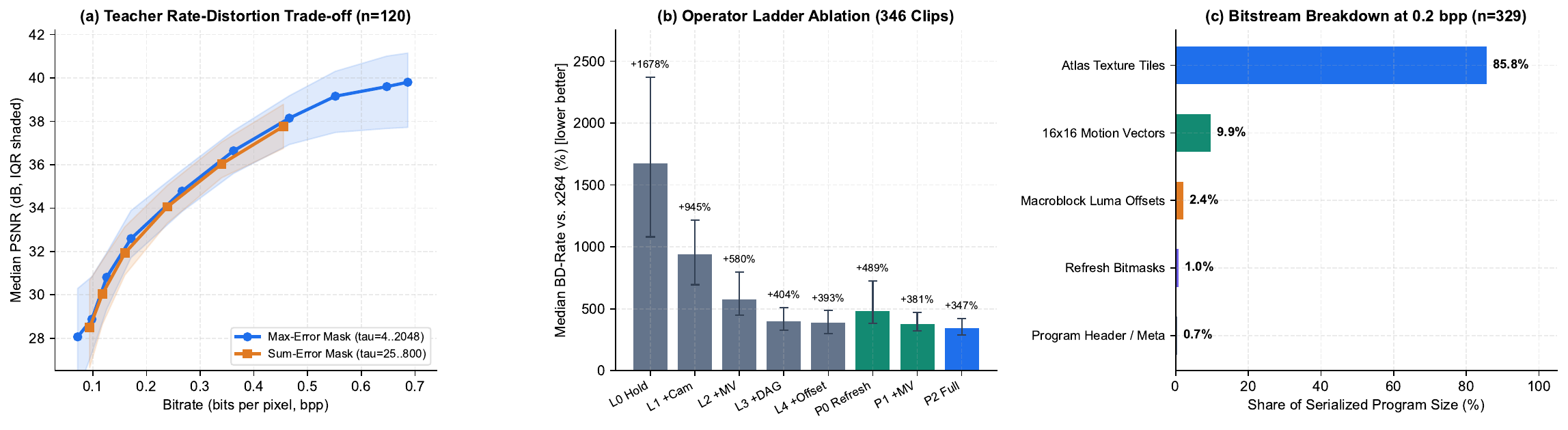}
\end{center}
\caption{Program representation diagnostics. (a) Teacher rate-distortion curves across 120 clips comparing max-error and sum-error refresh masks (median PSNR with IQR shading). (b) Operator ladder ablation over 346 clips (median BD-rate vs.\ \texttt{x264} with IQR bars). (c) Serialized byte breakdown at $0.2\,\text{bpp}$ across 329 clips.}
\label{fig:rd_and_operators}
\end{figure*}

To examine the rate-distortion behavior and primitive contributions of our program representation, Figure~\ref{fig:rd_and_operators} summarizes benchmark diagnostics of the deterministic encoder. Across 120 clips swept over 16 refresh thresholds (Figure~\ref{fig:rd_and_operators}(a)), max-error macroblock selection ($\tau = 4\dots 2048$) consistently outperforms sum-error selection across $0.07$--$0.69\,\text{bpp}$, reaching $28.06$--$39.80\,\text{dB}$ median PSNR. Across 346 clips on the operator ladder (Figure~\ref{fig:rd_and_operators}(b)), progressively enabling global camera warps ($\mathrm{L1}$), block motion ($\mathrm{L2}$), causal chaining ($\mathrm{L3}$), macroblock offsets ($\mathrm{L4}$), and conditional tile refresh ($\mathrm{P2}$) lowers median BD-rate relative to \texttt{x264} from $+1678\%$ down to $+347\%$. At $0.2\,\text{bpp}$ (Figure~\ref{fig:rd_and_operators}(c)), serialized bytes are dominated by atlas texture tiles ($85.8\%$) and $16\times 16$ motion vectors ($9.9\%$), with negligible container metadata ($0.7\%$).

\begin{figure*}[t]
\begin{center}
\includegraphics[width=0.98\textwidth]{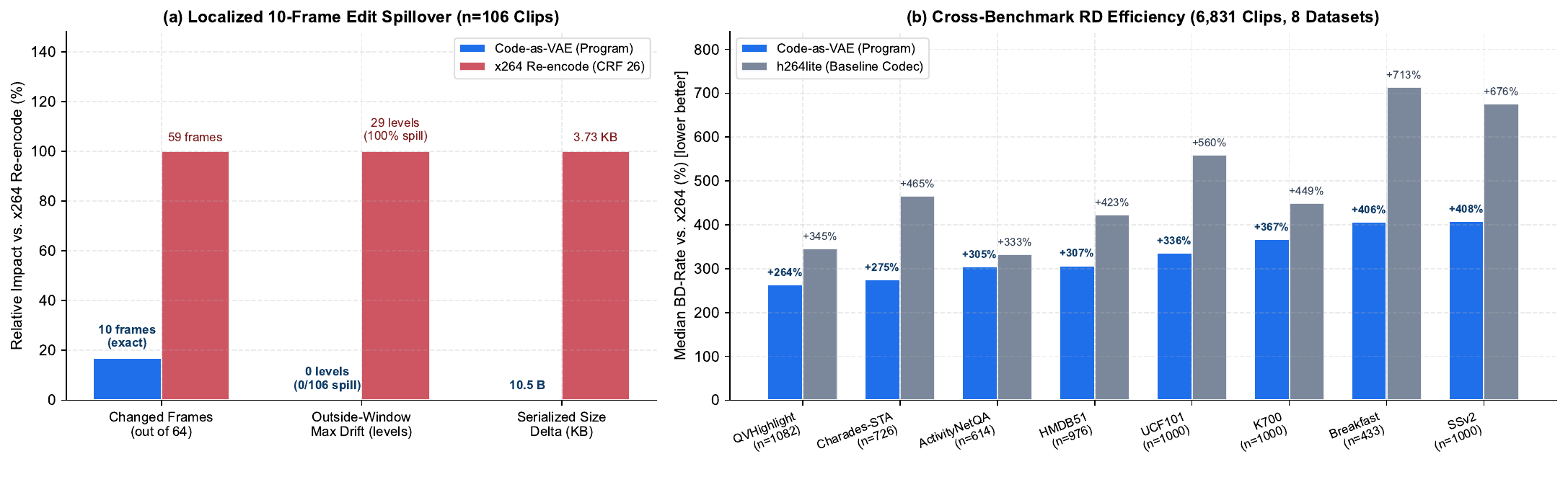}
\end{center}
\caption{Editability and cross-benchmark evaluation. (a) Localized 10-frame editing spillover across 106 clips: Code-as-VAE achieves $0$ outside-window pixel drift and $10.5\,\text{B}$ median size change, whereas \texttt{x264} re-encoding affects 59 frames and $3.73\,\text{KB}$. (b) Cross-benchmark BD-rate across 6,831 clips from eight datasets against \texttt{h264lite}.}
\label{fig:editing_and_benchmarks}
\end{figure*}

Figure~\ref{fig:editing_and_benchmarks} quantifies the structural editability and cross-benchmark performance of Code-as-VAE. When applying a $+12.5\%$ luma gain to 10 consecutive frames across 106 clips (Figure~\ref{fig:editing_and_benchmarks}(a)), Code-as-VAE modifies only the 10 target frames with $0$ pixel drift outside the edited window in $106/106$ clips and a median serialized delta of $10.5\,\text{B}$; by contrast, re-encoding with \texttt{x264} (CRF 26) alters a median of $59$ of $64$ frames, induces $29$ intensity levels of outside-window drift, and adds $3.73\,\text{KB}$. Across all 6,831 clips spanning the eight evaluation datasets (Figure~\ref{fig:editing_and_benchmarks}(b)), Code-as-VAE consistently outperforms the lightweight \texttt{h264lite} codec in median BD-rate.

\section{Future Work}

Following the latent video diffusion paradigm of first establishing a reliable autoencoder before generative extrapolation, we have largely completed an initial prototype for generating real videos on top of our learned code-latent reconstruction framework. However, the generative pipeline is not yet sufficiently mature in long-horizon temporal consistency~\citep{wang2026opis} and fine-grained texture fidelity to warrant full empirical claims. Accordingly, this preprint deliberately restricts its scope to video reconstruction, aiming to offer the community a fresh perspective on interpretable, strictly locally editable video representations. We will progressively refine the generative extension and release the complete generation pipeline and benchmarks in upcoming updates.

\section{Conclusion}

We have presented \textbf{Code-as-VAE}, which replaces opaque bitstreams and black-box neural latent tensors with human-readable visual programs executed by a fixed deterministic YUV interpreter as video latents. By decoupling compact symbolic planning from low-level block search and combining supervised fine-tuning with GRPO reinforcement learning using verifiable execution rewards, our approach achieves code-based reconstruction of real videos.

\bibliography{example_paper}
\bibliographystyle{icml2027}

\newpage
\appendix
\onecolumn
\section{Additional Qualitative Video Reconstruction Cases}
\label{app:more_cases}

\begin{figure}[htbp]
\begin{center}
\includegraphics[width=0.98\textwidth]{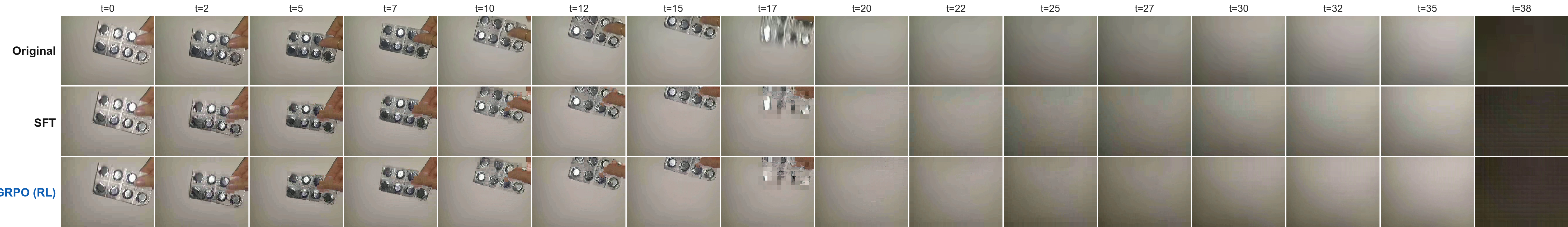}\\[2pt]
{\footnotesize (a) Something-Something v2 (39 frames, 4.9\,s): hand--object interaction across $t \in [0, 38]$}\\[5pt]
\includegraphics[width=0.98\textwidth]{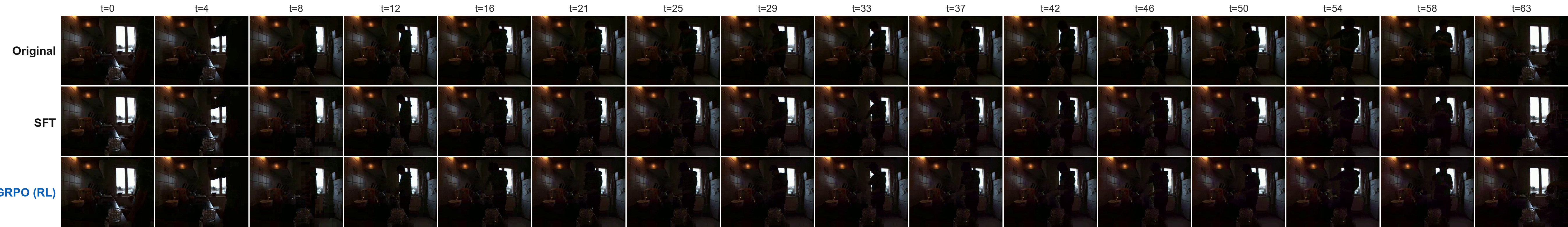}\\[2pt]
{\footnotesize (b) Breakfast -- Juice (64 frames, 8.0\,s): sustained kitchen activity across $t \in [0, 63]$}\\[5pt]
\includegraphics[width=0.98\textwidth]{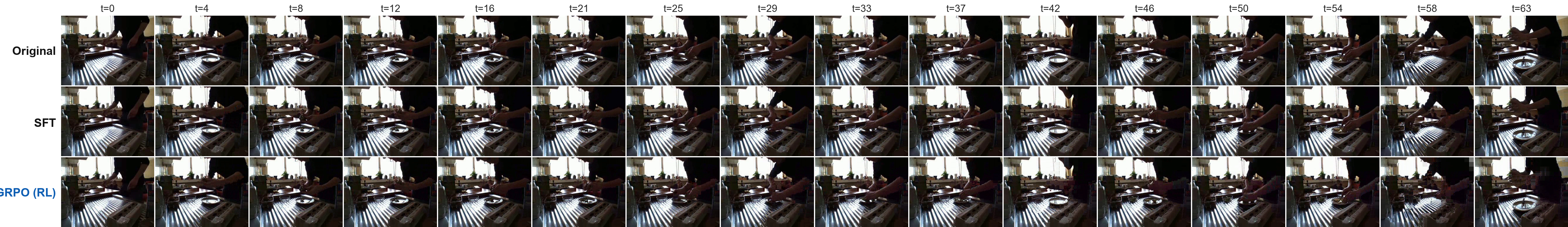}\\[2pt]
{\footnotesize (c) Breakfast -- Salad (64 frames, 8.0\,s): multi-step preparation across $t \in [0, 63]$}\\[5pt]
\includegraphics[width=0.98\textwidth]{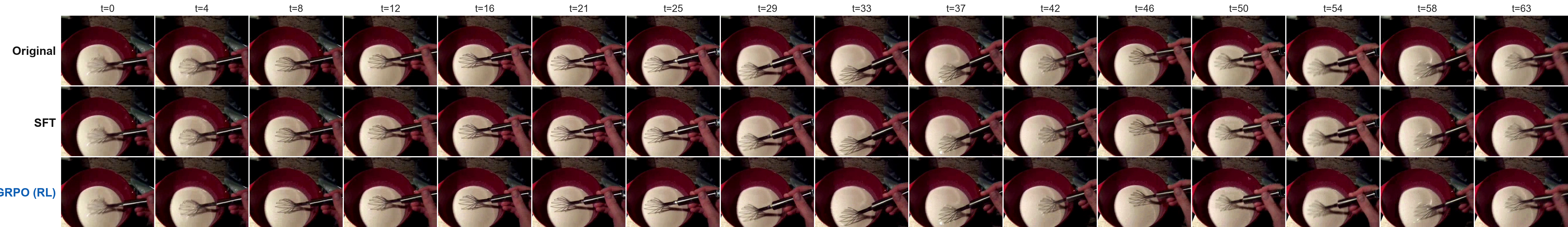}\\[2pt]
{\footnotesize (d) UCF101 -- Mixing (64 frames, 8.0\,s): dynamic articulated motion across $t \in [0, 63]$}\\[5pt]
\includegraphics[width=0.98\textwidth]{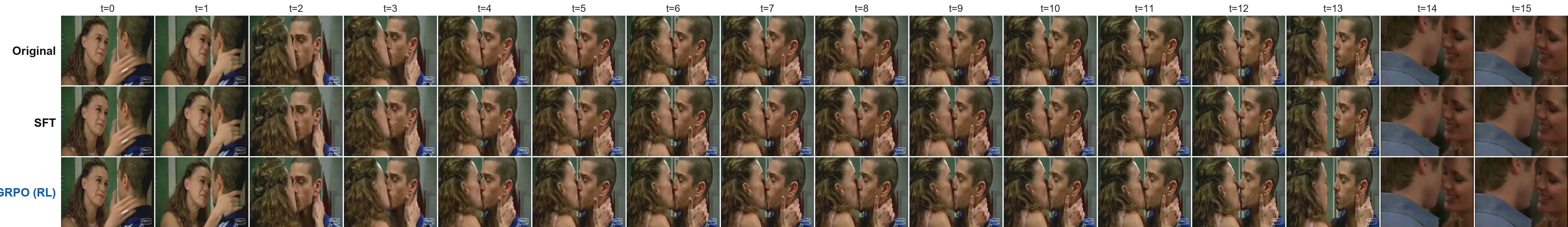}\\[2pt]
{\footnotesize (e) HMDB51 (16 frames, 2.0\,s): SFT $41.11\,\text{dB}$ $\rightarrow$ GRPO $44.85\,\text{dB}$ ($+3.74\,\text{dB}$)}
\end{center}
\caption{Additional 16-frame qualitative comparisons on five unseen real-video clips from Something-Something v2, Breakfast, UCF101, and HMDB51.}
\label{fig:app_real_cases}
\end{figure}

Figure~\ref{fig:app_real_cases} presents five additional unseen real-video validation clips spanning Something-Something v2, Breakfast, UCF101, and HMDB51 ($16$--$64$ frames), comparing Original, SFT, and GRPO reconstructions across $16$ uniformly sampled frames per clip. Across diverse camera motions, fine-grained hand--object interactions, and rapid scene transitions, GRPO consistently preserves sharp foreground boundaries and reduces temporal ghosting.

\begin{figure}[htbp]
\begin{center}
\includegraphics[width=0.98\textwidth]{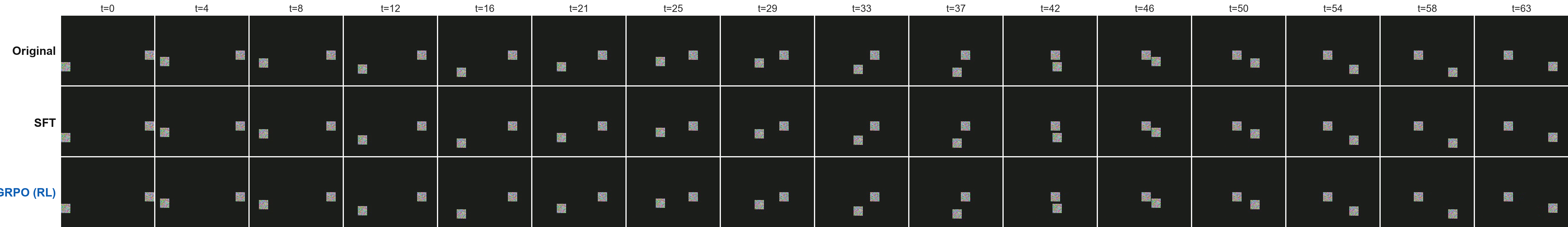}\\[2pt]
{\footnotesize (a) Rendered Sprites (64 frames, 8.0\,s): multi-sprite motion across $t \in [0, 63]$}\\[5pt]
\includegraphics[width=0.98\textwidth]{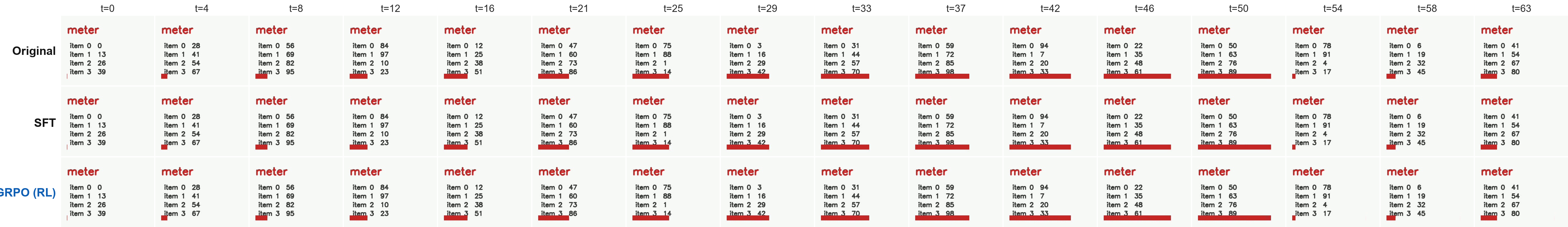}\\[2pt]
{\footnotesize (b) Rendered Text (64 frames, 8.0\,s): crisp typography and scrolling across $t \in [0, 63]$}\\[5pt]
\includegraphics[width=0.98\textwidth]{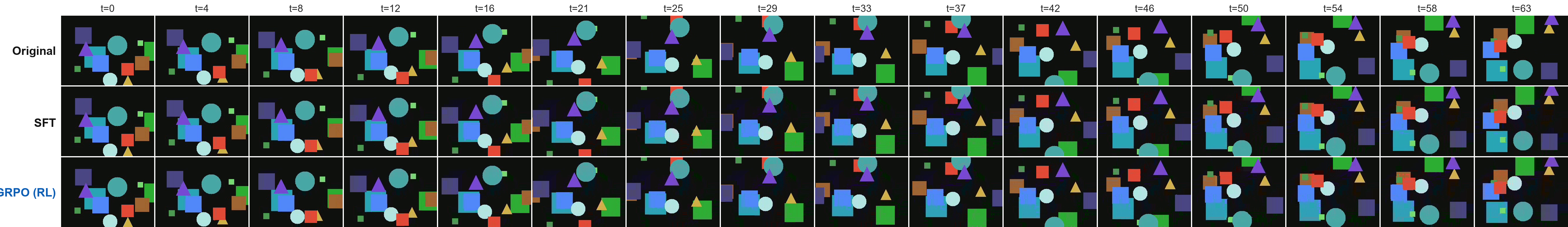}\\[2pt]
{\footnotesize (c) Rendered Shapes (64 frames, 8.0\,s): geometric trajectories across $t \in [0, 63]$}
\end{center}
\caption{Additional 16-frame qualitative comparisons on three 64-frame ($8.0\,\text{s}$) rendered synthetic validation clips.}
\label{fig:app_synth_cases}
\end{figure}

Figure~\ref{fig:app_synth_cases} further evaluates three 64-frame ($8.0\,\text{s}$) rendered synthetic clips covering moving sprites, crisp scrolling text, and geometric shapes, showing that the learned program latent reconstructs sharp synthetic edges and fine typography across long horizons without cross-frame smearing.

\end{document}